\documentclass[10pt,twocolumn,letterpaper]{article}
\usepackage[pagenumbers]{cvpr}
\usepackage{float}%
\usepackage{graphicx}
\usepackage{multirow}
\usepackage{capt-of}%
\usepackage{tikz}%
\definecolor{dwblue}{HTML}{4F86C6}\definecolor{pwpurple}{HTML}{8064B4}\definecolor{dwtint}{HTML}{EDF3FC}\definecolor{pwtint}{HTML}{F3EEFA}%
\newcommand{\colframe}[3]{\begin{tikzpicture}\node[draw=#1, fill=#2, line width=0.8pt, rounded corners=5pt, inner xsep=2pt, inner ysep=6pt]{#3};\end{tikzpicture}}%
\makeatletter
\renewcommand\NAT@sort@cites[1]{%
  \let\NAT@cite@list\@empty
  \@for\@citeb:=#1\do{\expandafter\NAT@star@cite\@citeb\@@}%
  \if@filesw\protected@write\@auxout{}{\string\citation{\NAT@cite@list}}\fi
  \@ifnum{\NAT@sort>\z@}{\expandafter\NAT@sort@cites@\expandafter{\NAT@cite@list}}{}%
}
\makeatother

\definecolor{cvprblue}{rgb}{0.21,0.49,0.74}
\usepackage[pagebackref,breaklinks,colorlinks,allcolors=cvprblue]{hyperref}
\title{DILUT: Difference-Indexed Look-Up Tables for Efficient Image Restoration}
\author{Jongwon Ko \qquad Jinook Lee \qquad Moon Gi Kang\\
School of Electrical and Electronic Engineering, Yonsei University\vspace{-6pt}}
\begin{document}
\maketitle
\begin{abstract}
Look-up table (LUT) methods enable fast image restoration on edge devices, since each precomputed output is retrieved by indexing with the input values. Multidimensional ($N$-D) LUTs index each entry by $N$ input values together and hold their interaction, but their storage grows exponentially with $N$. Later methods separate them into 1-D LUTs, each indexed by a single input value, so the storage grows linearly but the interaction between inputs arises only from stacked layers. To take the best of both structures, we propose Difference-Indexed Look-Up Tables (DILUT), a 1-D LUT network that holds this interaction within each block, as 2-D LUTs do. We first show that learned 2-D LUTs, which substantially improve accuracy over 1-D LUTs, are almost entirely expressed by 1-D LUTs of the two input values, their difference, and their sum, with the difference as the key. Our difference-indexed (DI) block sums the 1-D LUTs of the two input values and their difference for the best trade-off between expressiveness and cost, and accumulates its LUT outputs in a halving adder tree that compensates for most of the added inference time. Sensitivity-weighted knot removal (SKR) then stores each LUT as a few knots selected by the sensitivity of the network output, reducing the storage of DILUT-S5 by 6.5$\times$. Across super-resolution, denoising, and JPEG deblocking, DILUT is more accurate than prior 1-D LUT methods with smaller storage at comparable or shorter inference time.
\end{abstract}

\begin{figure}[t]\centering\includegraphics[width=\columnwidth]{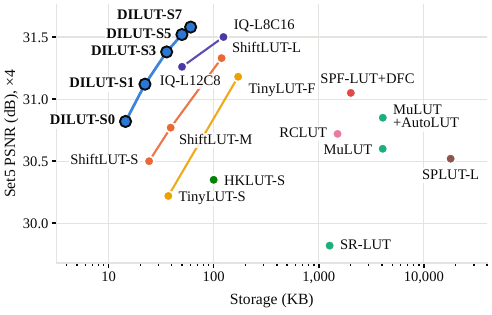}
\caption{\label{fig:teaser}\textbf{Storage versus Set5 PSNR ($\times4$) of LUT-based methods.}}
\end{figure}

\section{Introduction}
As smartphones and other edge devices adopt increasingly high-quality imaging systems, the demand for low-latency image restoration, such as super-resolution (SR), denoising, and JPEG deblocking, rises accordingly. Deep neural networks (DNNs) excel at these tasks~\cite{dong2016srcnn,kim2016vdsr,lim2017edsr,zhang2018rcan,zhang2017dncnn,liang2021swinir}, but the large number of multiplications and additions they require per pixel hinders low-latency processing on these devices. Depthwise separable convolutions~\cite{chollet2017xception,howard2017mobilenets} and integer quantization~\cite{jacob2018quantization} reduce this cost, but running a deep network remains costly.

Methods based on look-up tables (LUTs) have received growing attention for this purpose~\cite{li2024mulutpami,li2024tinylut,zeng2026shiftlut,yang2025dnlut}. They eliminate network computation by precomputing the outputs of a trained network, so inference is reduced to table reads~\cite{jo2021srlut}. Early multidimensional (\mbox{$N$-D}) LUTs index each entry by $N$ input values together and thus hold their interaction, but the storage grows exponentially with $N$, limiting $N$ to approximately four. Subsequent \mbox{$N$-D} methods enlarge the receptive field by combining LUTs with complementary indexing patterns and by cascading multiple LUT stages~\cite{li2022mulut,li2024mulutpami,ma2022splut,huang2024hklut}, yet still require large storage for their accuracy (Fig.~\ref{fig:teaser}). Recent methods instead sum \mbox{1-D} LUTs indexed by single inputs, keeping the storage growth linear~\cite{li2024tinylut,yin2024ecnn,zeng2026shiftlut}. Since each \mbox{1-D} LUT depends on a single input, these methods obtain the interaction between inputs only by stacking layers of parallel LUTs~\cite{liu2025kan}.

We aim to take the best of both structures by combining the interaction held within \mbox{$N$-D} LUTs with the linear storage growth of \mbox{1-D} LUTs. However, with \mbox{1-D} LUTs indexed by single inputs, the interaction between two inputs can be held within a block only by a \mbox{2-D} LUT, which reintroduces the exponential growth. To overcome this, we propose Difference-Indexed Look-Up Tables (DILUT), a \mbox{1-D} LUT network that holds the interaction between inputs within each block, as \mbox{2-D} LUTs do. To the best of our knowledge, no prior \mbox{1-D} LUT network does so.

\begin{figure*}[t]\centering
\begin{subfigure}[t]{4.547in}\centering\includegraphics{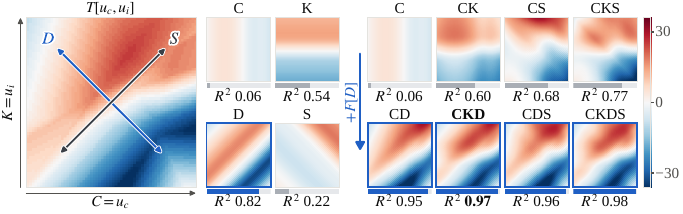}\caption{One learned depthwise \mbox{2-D} LUT and its least-squares expressions}\label{fig:planes-a}\end{subfigure}\hfill
\begin{subfigure}[t]{2.309in}\centering\includegraphics{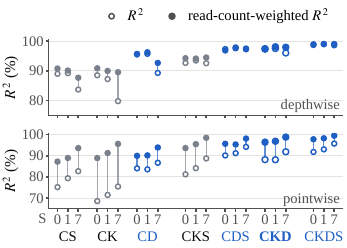}\caption{$R^2$ over all learned \mbox{2-D} LUTs}\label{fig:planes-b}\end{subfigure}
\caption{\label{fig:planes}\textbf{A learned \mbox{2-D} LUT expressed by sums of \mbox{1-D} LUTs.} (a) A depthwise \mbox{2-D} LUT of S7 and its least-squares expressions by each kind and form, with $R^2$ over its $64^2$ entries. (b) $R^2$ of all \mbox{2-D} LUTs of S0, S1, and S7 (ShiftLUT-S/M/L depths). Forms with $D$ are in blue.}%
\end{figure*}

We first show that replacing the value-indexed LUTs of a \mbox{1-D} LUT network with \mbox{2-D} LUTs substantially improves its accuracy (Sec.~\ref{sec:twod}), and that the learned \mbox{2-D} LUTs are almost entirely expressed by a combination of four kinds of \mbox{1-D} LUTs (Sec.~\ref{sec:planes} and Fig.~\ref{fig:planes}). Each \mbox{2-D} LUT is indexed by an input value (K) and a reference value (C) such as the window center or the channel mean, and the four kinds by C, K, their difference (D), and their sum (S).%

On this basis, we propose the difference-indexed (DI) block as the core of DILUT. The DI block sums the C, K, and D LUTs because this combination gives the best trade-off between expressiveness and cost (Sec.~\ref{sec:select}).
The DI blocks are not converted from the learned \mbox{2-D} LUTs but trained from scratch, and the storage growth remains linear. However, the DI block reads 17 LUTs per depthwise output instead of 9, which adds inference time. To compensate, we accumulate the LUT outputs in a halving adder tree~\cite{adams2022averaging} (Sec.~\ref{sec:tree}), which adds them in pairs with halving additions and keeps all but the last level in 8 bits at full SIMD width, recovering most of the added time with almost no loss of accuracy.

We further propose sensitivity-weighted knot removal (SKR), which reduces the storage of DILUT-S5 with five trunk blocks by 6.5$\times$ (Sec.~\ref{sec:skr}). SKR represents each LUT by a few knots, each holding a position and a value, and the LUT is linearly interpolated between them. Starting from a knot at every entry, SKR greedily removes the knot whose removal least increases the output error, as predicted from the sensitivity of the network output to each entry. The remaining knot values are then fine-tuned. For inference, each knot LUT is expanded into a dense int8 LUT, so the LUT reads remain unchanged.

Our main contributions are summarized as follows.
\begin{itemize}\setlength{\itemsep}{0pt}
\item We show that \mbox{2-D} LUTs substantially improve a \mbox{1-D} LUT network and that the learned \mbox{2-D} LUTs are almost entirely expressed by sums of \mbox{1-D} LUTs indexed by C, K, D, and S, among which D plays the key role (Sec.~\ref{sec:analysis}).
\item We propose the difference-indexed (DI) block, which sums the C, K, and D LUTs so that each block holds the interaction between inputs while the storage growth remains linear, and adopt the halving adder tree~\cite{adams2022averaging} to accumulate its LUT outputs (Sec.~\ref{sec:blocks}).
\item We propose sensitivity-weighted knot removal (SKR), which stores each LUT as a few knots selected by the sensitivity of the network output (Sec.~\ref{sec:skr}).
\end{itemize}

\section{Related work}
\paragraph{\mbox{$N$-D} LUT methods.} LUT-based methods store the outputs of a trained network for all input combinations, so their design has evolved around the number of inputs per LUT. SR-LUT~\cite{jo2021srlut} cached a network with a $2\times2$ receptive field in a \mbox{4-D} LUT. As the LUT size grows exponentially with the number of inputs, subsequent \mbox{$N$-D} methods enlarged the receptive field with parallel and cascaded LUTs~\cite{li2022mulut,li2024mulutpami,ma2022splut,zhang2025lisplut,liu2023rclut,li2024dfc,huang2024hklut,xu2025autolut,zhang2025rfelut,yang2025dnlut}. MuLUT~\cite{li2022mulut,li2024mulutpami} added LUTs with complementary indexing patterns in parallel and cascaded two such stages, SPLUT~\cite{ma2022splut,zhang2025lisplut} processed the most and least significant bits in parallel branches, RCLUT~\cite{liu2023rclut} added averaged \mbox{1-D} LUTs, and SPF-LUT~\cite{li2024dfc} stacked five LUT groups. HKLUT~\cite{huang2024hklut} adopted asymmetric branches, AutoLUT~\cite{xu2025autolut} learned the sampling of its inputs, RFE-LUT~\cite{zhang2025rfelut} used irregular dilated convolutions, and DnLUT~\cite{yang2025dnlut} indexed LUTs by pairs of color channels. Since most of their LUTs index several pixels, \mbox{$N$-D} methods still require large storage for their accuracy (Tab.~\ref{tab:main}).

\paragraph{\mbox{1-D} LUT methods.} To avoid this exponential growth, \mbox{1-D} LUT methods indexed each LUT by a single input, so their storage grew only linearly~\cite{li2024tinylut,zeng2026shiftlut,yin2024ecnn,zhang2026iqlut}. TinyLUT~\cite{li2024tinylut} separated an \mbox{$N$-D} LUT into parallel \mbox{1-D} LUTs and split each input into its most and least significant bits, and ShiftLUT~\cite{zeng2026shiftlut} enlarged its receptive field with learnable spatial shifts. ECNN~\cite{yin2024ecnn} indexed each LUT of the expanded convolution~\cite{yin2024eclut} by a single pixel, and IQ-LUT~\cite{zhang2026iqlut} lowered the index bit depth of ECNN. However, each layer of these \mbox{1-D} LUT methods remains additive in its single inputs~\cite{hastie1986gam}, so the nonlinear interaction between inputs arises only across stacked layers~\cite{liu2025kan}. DILUT retains these structures but adds \mbox{1-D} LUTs indexed by the difference between two inputs, so that each DI block holds this interaction.

\paragraph{Additive models and pixel differences.} A sum of \mbox{1-D} functions holds no interaction between inputs when each function takes a single input~\cite{hastie1986gam}, and holds more of it as they take more linear combinations of the inputs~\cite{friedman1981ppr}. Kolmogorov--Arnold networks~\cite{liu2025kan} obtain it by stacking such sums, and KANEL\'E~\cite{hoang2025kanele} maps them to LUTs. Hand-designed bilateral loop filters for video coding~\cite{wennersten2017bilateral} weight each neighbor by its difference from the center pixel and read the weight from a difference-indexed LUT. Difference convolutions~\cite{yu2020cdcn,su2021pidinet} learn linear weights on pixel differences. DILUT instead learns \mbox{1-D} LUTs of the difference together with those of the two values and sums them within each block.

\paragraph{LUT compression.} LUT compression has moved from uniform sampling of the inputs to an adaptive placement of the stored entries~\cite{jo2021srlut,li2022mulut,li2024dfc,zhang2025lisplut,zhang2025rfelut,li2024tinylut,zeng2026shiftlut,zhang2026iqlut}. For \mbox{$N$-D} LUTs, SR-LUT~\cite{jo2021srlut} sampled each input at an interval of $2^4$ and interpolated between the samples, and MuLUT~\cite{li2022mulut} fine-tuned the sampled values. DFC~\cite{li2024dfc} kept the entries near the diagonal dense, LISPLUT~\cite{zhang2025lisplut} learned non-uniform quantization thresholds, and RFE-LUT~\cite{zhang2025rfelut} learned a lattice vector quantizer. For \mbox{1-D} LUTs, TinyLUT~\cite{li2024tinylut} lowered the index bit depth by splitting the input bits, ShiftLUT~\cite{zeng2026shiftlut} chose for each LUT the largest sampling stride within an error bound, and IQ-LUT~\cite{zhang2026iqlut} quantized the inputs non-uniformly. None of these methods places the stored entries by the sensitivity of the network output. Post-training quantization and pruning apply such a sensitivity~\cite{lecun1989obd,nagel2020adaround,frantar2022obc,frantar2023gptq} to network weights, not to LUT entries. SKR stores each LUT as a few knots and greedily removes~\cite{visvalingam1993line} the knot whose removal least increases the output error predicted by this sensitivity.

\section{Analysis of learned \mbox{2-D} LUTs}\label{sec:analysis}
\begin{figure*}[t]\centering\begin{subfigure}[t]{\textwidth}\centering\includegraphics[width=\linewidth]{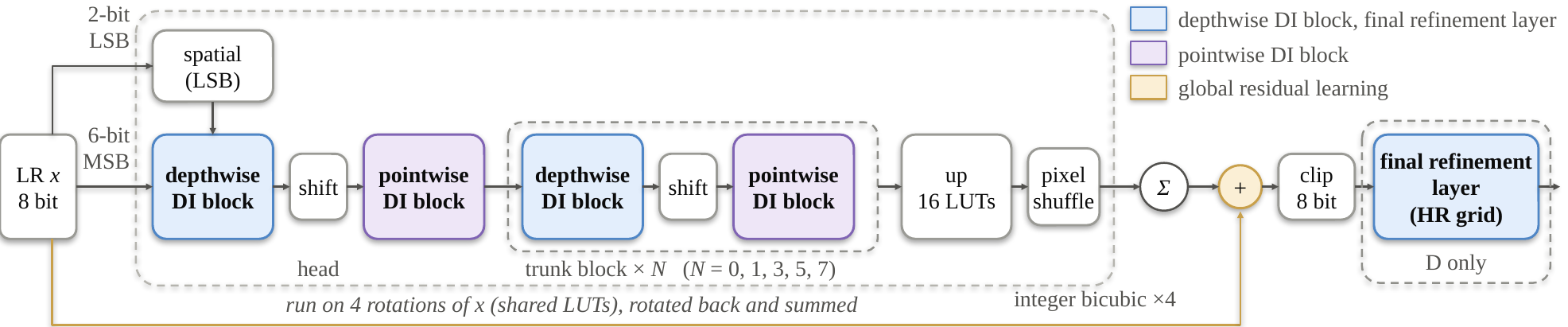}\caption{Overall structure of DILUT}\label{fig:arch-a}\end{subfigure}\\[4pt]
\begin{subfigure}[t]{0.49\textwidth}\centering\colframe{dwblue}{dwtint}{\includegraphics[width=\dimexpr\linewidth-4.8pt\relax]{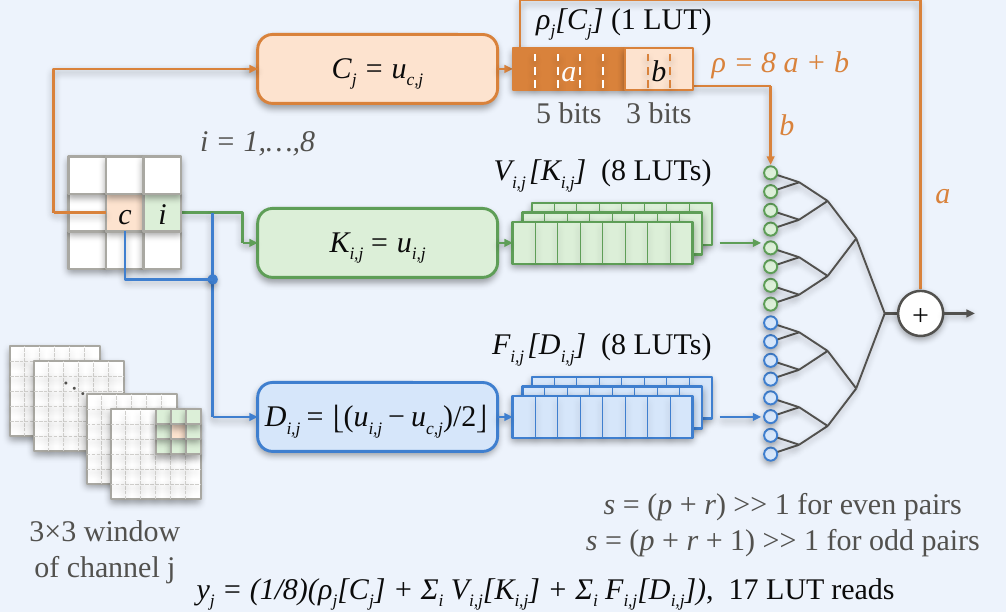}}\caption{Structure of the depthwise DI block}\label{fig:arch-b}\end{subfigure}\hfill\begin{subfigure}[t]{0.49\textwidth}\centering\colframe{pwpurple}{pwtint}{\includegraphics[width=\dimexpr\linewidth-4.8pt\relax]{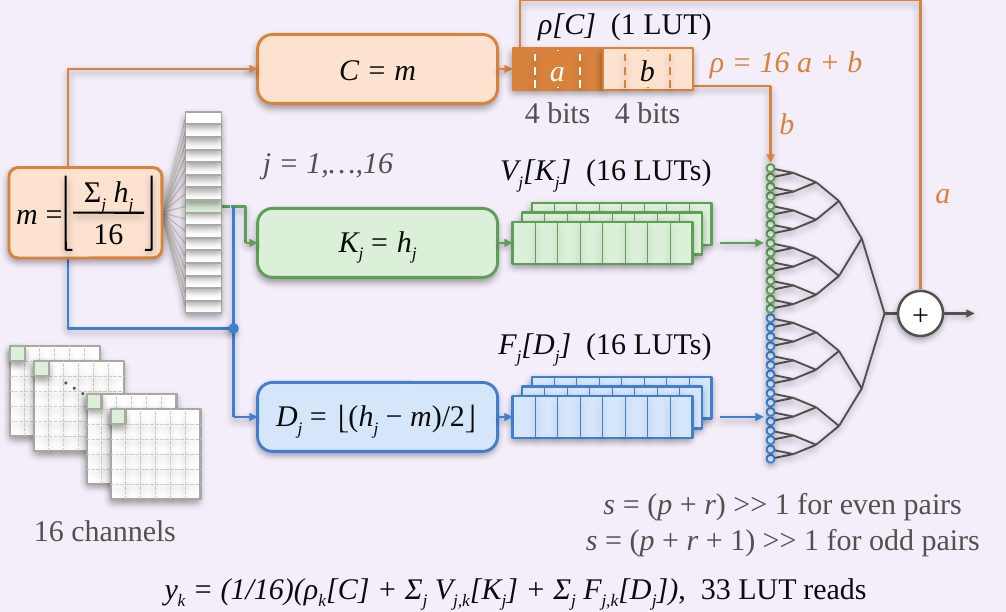}}\caption{Structure of the pointwise DI block}\label{fig:arch-c}\end{subfigure}
\caption{\label{fig:arch}\textbf{Architecture of DILUT.} The blue and purple layers are introduced by DILUT and use the halving adder tree.}
\end{figure*}
\subsection{Replacing \mbox{1-D} LUTs with \mbox{2-D} LUTs}\label{sec:twod}
We analyze the network of ShiftLUT~\cite{zeng2026shiftlut}, which builds on TinyLUT~\cite{li2024tinylut}. It is the architecture of Fig.~\ref{fig:arch-a} with \mbox{1-D} LUT blocks in place of the DI blocks and without the two output stages of global residual learning and the final refinement layer (Sec.~\ref{sec:overview}). Each of its head and $N$ trunk blocks consists of a depthwise block that sums one \mbox{1-D} LUT per pixel of a $3\times3$ window and a pointwise block that sums one \mbox{1-D} LUT per channel over 16 channels. Every LUT is indexed by a single 6-bit value, so the response to one input cannot depend on another. To give each LUT a second input, we pair its input value $K$ with a reference value $C$. In space, $C$ is the window center $u_c$, and the reads concentrate near the diagonal $K=C$, as neighboring pixels differ little~\cite{li2024dfc}. Channels have no center, so a pointwise block takes as $C$ the channel mean $m$, which depends on every channel and keeps the reads near the diagonal. In both blocks, 86--96\,\% of the reads fall within $|K-C|\le16$, more at every depth than with another channel (70--87\,\%) or a fixed value (81--89\,\%) as $C$. We call the network with $N$ trunk blocks S$N$ and analyze S0, S1, and S7.

We replace the \mbox{1-D} LUT of every $K$ in the head and trunk blocks with a \mbox{2-D} LUT $T[C,K]$ of $64^2$ entries instead of 64, so that a block with $n$ inputs computes
\begin{equation}
y=\frac1n\sum_{i=1}^{n}T_i[C,K_i],\label{eq:twod}
\end{equation}
where $n=8$, $C=u_c$, and $K_i=u_i$ in a depthwise block and $n=16$, $C=m$, and $K_i=h_i$ in a pointwise block. The branch of the least significant bits (LSB) and the upsampling layer of ShiftLUT remain unchanged. Compared with CK blocks that sum \mbox{1-D} LUTs of the same $C$ and $K$, these \mbox{2-D} LUTs raise the five-benchmark PSNR (Sec.~\ref{sec:sr}) by 0.17--0.22\,dB at every depth (Tab.~\ref{tab:expr}) but take 12.6\,MB of storage for $N=7$.

\subsection{Expressing learned \mbox{2-D} LUTs with \mbox{1-D} LUTs}\label{sec:planes}
The learned \mbox{2-D} LUTs, however, can be expressed by sums of \mbox{1-D} LUTs whose indices combine the two inputs. We use four kinds of LUTs $\rho[C]$, $V[K]$, $F[D]$, and $H[S]$ indexed by $C$, $K$, their difference $D=\lfloor(K-C)/2\rfloor$, and their sum $S=\lfloor(C+K)/2\rfloor$, where $D$ and $S$ are halved from 7 to 6 bits so that every LUT has 64 entries. We express the block of Eq.~(\ref{eq:twod}) as
\begin{equation}
y\approx\frac1n\Bigl(\rho[C]+\sum_{i=1}^{n}\bigl(V_i[K_i]+F_i[D_i]+H_i[S_i]\bigr)\Bigr),\label{eq:oned}
\end{equation}
where $\rho[C]$ gathers the LUTs of $C$ of all $n$ pairs since they share $C$. Each \mbox{2-D} LUT read is thus replaced by additions of \mbox{1-D} LUT reads. A sum of $\rho[C]$ and $V[K]$ holds no interaction, whereas a sum with $F[D]$ or $H[S]$ closely expresses every polynomial of $C$ and $K$ up to degree two, \eg, $C\cdot K=\tfrac12\bigl(C^2+K^2-(K-C)^2\bigr)$. Since $\rho[C]$ is read once per output whereas $V[K]$, $F[D]$, and $H[S]$ each add $n$ reads per output, every block form keeps $\rho[C]$ and adds a combination of the other kinds. Each form is named by its indices, \eg, CKD for $\rho[C]+V[K]+F[D]$. We fit every learned \mbox{2-D} LUT $T$ by every form and report the share of its variance that the least-squares fit $\hat T$ reproduces, $R^2=1-\sum_z w_z(T_z-\hat T_z)^2/\sum_z w_z(T_z-\bar T)^2$ with $w_z=1$ (Fig.~\ref{fig:planes-b}). Here $z$ runs over the entries of all depthwise or all pointwise LUTs and $\bar T$ is the mean of each LUT, so $R^2$ is 1 when the form expresses $T$ exactly. Fig.~\ref{fig:planes-a} visualizes how the sums approach a learned LUT. With all four kinds, $R^2$ exceeds 90\,\% at every depth and 97\,\% when weighted by the reads (Sec.~\ref{sec:select}), so the four kinds express almost all of the learned \mbox{2-D} LUTs.

\subsection{Selecting the block form}\label{sec:select}
As the network reads the entries near the diagonal far more often, we measure expressiveness by the weighted $R^2$. It sets $w_z$ in both the fit and the score to the number of reads of entry $z$ on DIV2K and thus equals the $R^2$ of the LUT outputs over all reads. It follows the accuracy of the forms trained from scratch far more closely than the unweighted $R^2$, with a correlation of 0.93--0.97 against 0.73--0.80 at each depth (Fig.~\ref{fig:planes-b} and Tab.~\ref{tab:expr}). We then weigh this expressiveness against the cost of a form, as every kind added to $\rho[C]$ stores and reads 8 or 16 more LUTs per output and adds inference time (Tab.~\ref{tab:expr}). The forms with two kinds cost the least but also express the least. CKDS and CKD have the highest weighted $R^2$ at every depth, as $F[D]$ adds more to CK than $H[S]$ does, whereas $R^2$ over all entries mostly ranks CDS above CKD. However, CKDS adds little to CKD for its cost. Among the forms with three kinds and the same storage, CKD runs as fast as CKS and faster than CDS, which computes two combined indices. We therefore build DILUT from CKD blocks, which are also the most accurate of these forms at S0 and S1, and at S7 with the output stages (Tab.~\ref{tab:forms}).

\section{Proposed method}
\subsection{Overall structure}\label{sec:overview}
DILUT inherits the backbone of TinyLUT~\cite{li2024tinylut} and ShiftLUT~\cite{zeng2026shiftlut} (Fig.~\ref{fig:arch-a}). The 8-bit input is split into its six most significant bits (MSB) for the main branch and its two least significant bits for a single-layer LSB branch. The main branch stacks a head block that reads the single input channel, $N$ trunk blocks, and an upsampling layer that maps the 16 channels to the $4\times4$ sub-pixels of every input pixel. Every depthwise and pointwise block adds its output to its input and clips the sum to 6 bits. We use $N=0,1,3,5,$ and 7 and name the models DILUT-S$N$. Learnable spatial shifts (LSS) move the channels entering each pointwise block, enlarging the receptive field without additional LUT reads. As in SR-LUT~\cite{jo2021srlut}, the network sums its outputs over four input rotations with shared LUTs.

DILUT replaces every depthwise and pointwise block with a DI block (Sec.~\ref{sec:blocks} and Figs.~\ref{fig:arch-b} and~\ref{fig:arch-c}) and adds two output stages. In global residual learning~\cite{kim2016vdsr}, the sum over the four rotations is added to the input. For SR, the input is upsampled by integer bicubic interpolation with 6-bit fixed-point weights~\cite{keys1981cubic}, as IQ-LUT~\cite{zhang2026iqlut} does bilinearly. The result $y$ is clipped to 8 bits and passes once through a final refinement layer (Sec.~\ref{sec:blocks}).

\subsection{Difference-indexed blocks}\label{sec:blocks}
A DI block computes Eq.~(\ref{eq:oned}) without $H[S]$, which is the CKD form. In a depthwise block (Fig.~\ref{fig:arch-b}), $n=8$ and each channel has its own LUTs. In a pointwise block (Fig.~\ref{fig:arch-c}), $n=16$, every LUT returns one value per output channel, and the reference is $C=m=\lfloor\sum_j h_j/16\rfloor$. The difference LUTs $F$ carry the interaction but are blind to a common shift of the pair, which $\rho$ and $V$ capture. The DI blocks are trained from scratch, not converted from \mbox{2-D} LUTs.

The final refinement layer uses only $D$ and refines every output pixel $y_c$ by adding $\frac18\sum_{i=1}^{8}R_i[q(y_i-y_c)]$ over its eight neighbors $y_i$ and clipping the sum to 8 bits, where $q$ maps each difference to 64 bins. As $y_c$ passes through, the layer needs neither $\rho$ nor $V$. Its eight LUTs take 512\,B and start at zero, so the layer begins as the identity, and it runs once on the output and adds little inference time (Sec.~\ref{sec:abl}).

\label{sec:tree}A DI block reads 17 LUTs per depthwise output and 33 per pointwise output (Sec.~\ref{sec:planes}), and adding their 8-bit outputs exactly requires 16-bit sums, which halves the number of values processed at once. To compensate, we accumulate the LUT outputs in a halving adder tree~\cite{adams2022averaging}. The tree adds the outputs in pairs and halves each pair sum as $s=(p+r)\mathbin{>\!\!>}1$ for even pairs and $s=(p+r+1)\mathbin{>\!\!>}1$ for odd pairs. Every partial sum thus stays in 8 bits, and only the last level adds without halving. This alternating rounding keeps the expected bias at zero, and the tree is within 0.03\,dB of exact summation (Tab.~\ref{tab:tree}). These halvings realize the factor $\frac1n$ of Eq.~(\ref{eq:oned}). With $\rho[C]=na+b$, $b$ is added to one leaf and $a$ to the output (Fig.~\ref{fig:arch}). The tree is applied to the DI blocks and the final refinement layer, and the LSB branch and the upsampling layer keep exact sums.
\begin{figure}[t]\centering\includegraphics[width=\columnwidth]{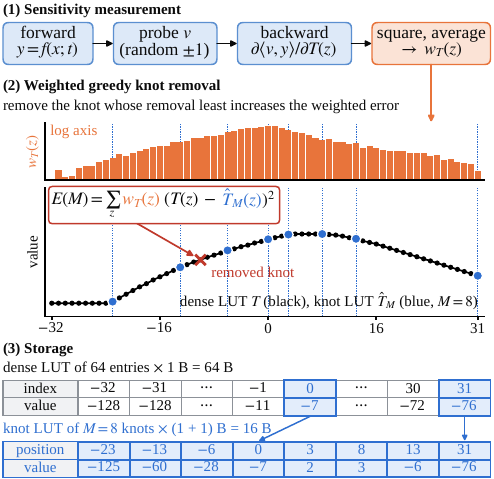}%
\caption{\label{fig:dkr}\textbf{Overall process of sensitivity-weighted knot removal (SKR).}}
\end{figure}%
\begin{table*}[t]\centering\footnotesize\renewcommand{\arraystretch}{0.93}
\caption{\textbf{Quantitative comparison for single image $\times4$ SR.} In Tabs.~\ref{tab:main}--\ref{tab:db}, the best LUT result is in bold and the second best is underlined.\label{tab:main}}%
\setlength{\tabcolsep}{3.2pt}\begin{tabular}{llrrrcccccc}\toprule
 & & & \multicolumn{2}{c}{Time (ms)} & \multicolumn{6}{c}{PSNR (dB) / SSIM}\\\cmidrule(lr){4-5}\cmidrule(lr){6-11}
 & Method & Storage & 1-core & 4-core & Set5 & Set14 & BSD100 & Urban100 & Manga109 & Average\\
\midrule
\multirow{7}{*}{\shortstack[l]{\mbox{$N$-D}\\LUTs}} & SR-LUT~\cite{jo2021srlut} & 1.27\,MB & 8.1 & 4.3 & 29.82/0.8478 & 27.01/0.7355 & 26.53/0.6953 & 24.02/0.6990 & 26.80/0.8380 & 26.84/0.7631 \\
 & MuLUT~\cite{li2022mulut} & 4.06\,MB & 47.3 & 12.7 & 30.60/0.8653 & 27.60/0.7541 & 26.86/0.7110 & 24.46/0.7194 & 27.90/0.8633 & 27.48/0.7826 \\
 & SPLUT-L~\cite{ma2022splut} & 18\,MB & 30.6 & 9.3 & 30.52/0.863 & 27.54/0.752 & 26.87/0.709 & 24.46/0.719 & 27.70/0.858 & 27.42/0.7802 \\
 & RCLUT~\cite{liu2023rclut} & 1.51\,MB & 96.7 & 24.9 & 30.72/0.8677 & 27.67/0.7577 & 26.95/0.7145 & 24.57/0.7253 & 28.05/0.8655 & 27.59/0.7861 \\
 & HKLUT-S~\cite{huang2024hklut} & 100\,KB & 20.0 & 5.6 & 30.35/0.859 & 27.39/0.748 & 26.73/0.706 & 24.23/0.711 & 27.38/0.852 & 27.22/0.7752 \\
 & MuLUT+AutoLUT~\cite{xu2025autolut} & 4.07\,MB & 236 & 59.6 & 30.85/0.8699 & 27.77/0.7584 & 26.96/0.7144 & 24.60/0.7257 & 28.27/0.8706 & 27.69/0.7878 \\
 & SPF-LUT+DFC~\cite{li2024dfc} & 2.02\,MB & 508 & 128 & 31.05/0.8755 & 27.88/0.7632 & 27.08/0.7190 & 24.81/0.7357 & 28.58/0.8779 & 27.88/0.7943 \\
\midrule
\multirow{7}{*}{\shortstack[l]{\mbox{1-D}\\LUTs}} & TinyLUT-S~\cite{li2024tinylut} & 37\,KB & 60.9 & 16.8 & 30.22/0.8535 & 27.33/0.7450 & 26.71/0.7042 & 24.19/0.7066 & 27.21/0.8458 & 27.13/0.7710 \\
 & TinyLUT-F~\cite{li2024tinylut} & 171\,KB & 552 & 166 & 31.18/0.8771 & 28.01/0.7630 & 27.13/0.7184 & 24.92/0.7397 & 28.83/0.8798 & 28.01/0.7956 \\
 & ShiftLUT-S~\cite{zeng2026shiftlut} & 24.3\,KB & 44.4 & 12.3 & 30.50/0.8609 & 27.54/0.7523 & 26.87/0.7103 & 24.39/0.7169 & 27.65/0.8563 & 27.39/0.7793 \\
 & ShiftLUT-M~\cite{zeng2026shiftlut} & 39.0\,KB & 72.0 & 19.7 & 30.77/0.8683 & 27.74/0.7582 & 26.98/0.7149 & 24.62/0.7272 & 28.18/0.8682 & 27.66/0.7874 \\
 & ShiftLUT-L~\cite{zeng2026shiftlut} & 119\,KB & 230.1 & 72.0 & 31.33/0.8798 & 28.11/0.7686 & 27.21/0.7230 & 25.12/0.7487 & 29.16/0.8870 & 28.19/0.8014 \\
 & IQ-L12C8~\cite{zhang2026iqlut} & 50\,KB & -- & -- & 31.26/0.8794 & 28.00/0.7660 & 27.14/0.7204 & 24.96/0.7427 & 28.86/0.8817 & 28.04/0.7980 \\
 & IQ-L8C16~\cite{zhang2026iqlut} & 124\,KB & -- & -- & 31.50/\underline{0.8838} & 28.12/0.7697 & 27.22/\underline{0.7238} & 25.14/0.7500 & 29.17/0.8878 & 28.23/0.8030 \\
\midrule
\multirow{5}{*}{Ours} & DILUT-S0 & 14.5\,KB & 48.4 & 13.4 & 30.82/0.8702 & 27.79/0.7589 & 27.01/0.7140 & 24.66/0.7283 & 28.18/0.8691 & 27.69/0.7881 \\
 & DILUT-S1 & 22.2\,KB & 78.0 & 24.9 & 31.12/0.8767 & 27.98/0.7641 & 27.13/0.7186 & 24.91/0.7393 & 28.67/0.8784 & 27.96/0.7954 \\
 & DILUT-S3 & 35.7\,KB & 137.8 & 50.0 & 31.38/0.8813 & 28.14/0.7685 & 27.23/0.7222 & 25.15/0.7488 & 29.14/0.8865 & 28.21/0.8015 \\
 & DILUT-S5 & 49.9\,KB & 197.9 & 65.7 & \underline{31.52}/0.8836 & \underline{28.24}/\underline{0.7704} & \underline{27.29}/\underline{0.7238} & \underline{25.29}/\underline{0.7541} & \underline{29.39}/\underline{0.8905} & \underline{28.35}/\underline{0.8045} \\
 & DILUT-S7 & 60.4\,KB & 257.6 & 86.3 & \textbf{31.58}/\textbf{0.8849} & \textbf{28.26}/\textbf{0.7722} & \textbf{27.31}/\textbf{0.7258} & \textbf{25.37}/\textbf{0.7575} & \textbf{29.51}/\textbf{0.8927} & \textbf{28.41}/\textbf{0.8066} \\
\bottomrule\end{tabular}
\end{table*}

\begin{figure*}[t]\centering\includegraphics[width=0.95\textwidth]{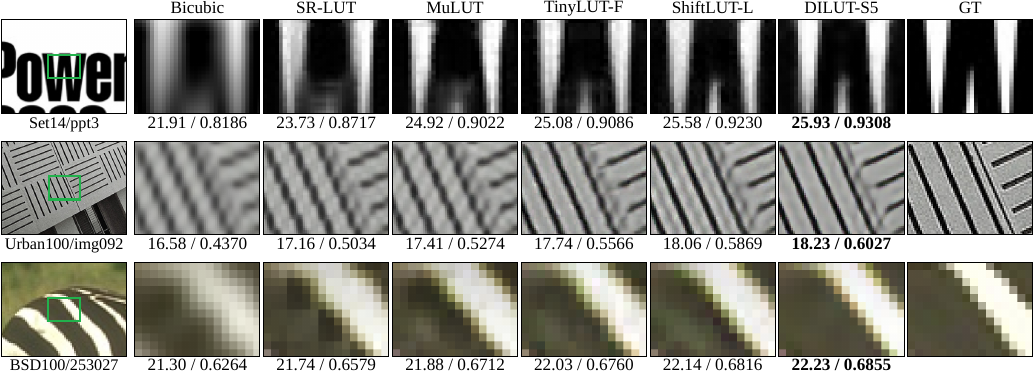}%

\caption{\textbf{Qualitative comparison for single image $\times4$ SR.} PSNR/SSIM is of the whole image here and of the crop in Figs.~\ref{fig:qualdn} and~\ref{fig:qualdb}.\label{fig:qualsr}}%
\end{figure*}%
\begin{figure*}[t]%
\begin{minipage}[t]{\columnwidth}\centering{\centering\footnotesize\renewcommand{\arraystretch}{0.93}
\captionof{table}{\textbf{Quantitative comparison for grayscale denoising.} \label{tab:dn}}
\setlength{\tabcolsep}{5pt}\begin{tabular}{llccc}\toprule
 & Method & Storage & Set12 & BSD68\\
\midrule
\multirow{4}{*}{LUT} & MuLUT~\cite{li2024mulutpami} & 489\,KB & 31.50 & 30.63\\
 & SPF-LUT+DFC~\cite{li2024dfc} & 596\,KB & 32.01 & 31.09\\
 & TinyLUT-F~\cite{li2024tinylut} & 187\,KB & 32.22 & 31.20\\
 & ShiftLUT-L~\cite{zeng2026shiftlut} & 60\,KB & \underline{32.43} & \underline{31.32}\\
DNN & DnCNN~\cite{zhang2017dncnn} & 2220\,KB & 32.86 & 31.73\\
\midrule
Ours & DILUT-S5 & 33.2\,KB & \textbf{32.52} & \textbf{31.46} \\
\bottomrule\end{tabular}
\par}

\vspace{4pt}%
\includegraphics[width=\columnwidth]{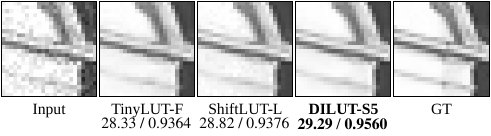}
\captionof{figure}{\textbf{Qualitative comparison for grayscale denoising.}\label{fig:qualdn}}
\end{minipage}\hfill
\begin{minipage}[t]{\columnwidth}\centering{\centering\footnotesize\renewcommand{\arraystretch}{0.93}
\captionof{table}{\textbf{Quantitative comparison for JPEG deblocking.} \label{tab:db}}
\setlength{\tabcolsep}{5pt}\begin{tabular}{llccc}\toprule
 & Method & Storage & Classic5 & LIVE1\\
\midrule
\multirow{4}{*}{LUT} & MuLUT~\cite{li2024mulutpami} & 489\,KB & 28.29 & 28.39\\
 & SPF-LUT+DFC~\cite{li2024dfc} & 596\,KB & 28.62 & 28.61\\
 & TinyLUT-F~\cite{li2024tinylut} & 187\,KB & 28.74 & 28.67\\
 & ShiftLUT-L~\cite{zeng2026shiftlut} & 60\,KB & \underline{29.12} & \underline{28.96}\\
DNN & ARCNN~\cite{dong2015arcnn} & 415\,KB & 28.76 & 28.77\\
\midrule
Ours & DILUT-S5 & 28.7\,KB & \textbf{29.23} & \textbf{28.98} \\
\bottomrule\end{tabular}
\par}

\vspace{4pt}%
\includegraphics[width=\columnwidth]{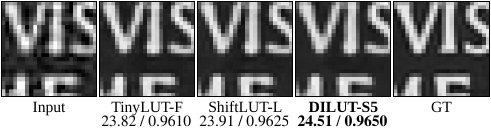}
\captionof{figure}{\textbf{Qualitative comparison for JPEG deblocking.}\label{fig:qualdb}}
\end{minipage}
\end{figure*}%

\subsection{Sensitivity-weighted knot removal (SKR)}\label{sec:skr}
The DI blocks double the LUTs and thus the storage of the backbone. SKR stores each dense \mbox{1-D} LUT of 64 int8 entries per output channel as a knot LUT of a few (position, value) pairs (Fig.~\ref{fig:dkr}) and decides how many knots each LUT keeps by how much the network output depends on it. The device expands each knot LUT into a dense int8 LUT once before inference, so the LUT reads are unchanged.

\paragraph{Sensitivity measurement.} Let $f(x;t)$ be the network output for an image $x$ as a function of all LUT entries $t$, with $P$ output pixels. To leading order, a small change $\delta$ of the entries changes the output by $\delta^{\top}G\,\delta/P$ in mean square, where $G=J^{\top}J$ and $J=\partial f/\partial t$. We keep the diagonal of $G$ as the sensitivity of each entry $T(z)$ of a LUT $T$,
\begin{equation}
w_T(z)=\frac{1}{P}\,\mathbb{E}_{x}\,\mathbb{E}_{v}\Bigl[\Bigl(\frac{\partial\langle v,f(x;t)\rangle}{\partial T(z)}\Bigr)^{2}\Bigr],\label{eq:sens}
\end{equation}
where $v$ has independent random $\pm1$ entries on the output pixels. As in randomized estimators of the Gauss--Newton diagonal~\cite{chapelle2011hfprecond,martens2012curvature}, each probe costs one backward pass with straight-through gradients~\cite{bengio2013ste}, and no ground truth is needed. We use four probes on each of 24 training crops. Like the read counts of Sec.~\ref{sec:select}, this sensitivity grows with how often an entry is read, but also with how much each read changes the output.

\paragraph{Weighted greedy knot removal.} For one LUT $T$ with sensitivities $w_T$, let $\hat T_M$ be its linear interpolation through $M$ knots that keep their original values, held constant beyond the end knots, and let
\begin{equation}
E(M)=\sum_{z}w_T(z)\bigl(T(z)-\hat T_M(z)\bigr)^{2}\label{eq:skr}
\end{equation}
be the predicted increase of the output error, summed over the output channels of $T$. Starting from all 64 entries, we repeatedly remove the knot whose removal increases $E$ least. On this removal path, we choose
\begin{equation}
M^{\star}=\arg\min_{M}\;E(M)+\lambda\,B(M),\label{eq:skr-k}
\end{equation}
where $B(M)$ is the storage of the knot LUT in bytes (per knot, one position byte and one int8 value per output channel of the LUT). A single $\lambda$ is shared by all LUTs of the network, so LUTs to which the output is sensitive keep more knots, and errors are placed in entries that are rarely read or have little effect. Since greedy removal orders the knots of every LUT, raising $\lambda$ lowers the storage monotonically, so one removal pass serves every $\lambda$ (Tab.~\ref{tab:rules} and Fig.~\ref{fig:ladder}). After removal, the knot values are fine-tuned with fixed positions under the deployed arithmetic of the halving adder tree (Sec.~\ref{sec:impl}), so the storage is unchanged.

\section{Experiments}
\subsection{Training details}\label{sec:impl}%

Following TinyLUT~\cite{li2024tinylut} and ShiftLUT~\cite{zeng2026shiftlut}, we train all models on DIV2K~\cite{agustsson2017div2k} with random $48\times48$ single-channel crops, flips, and rotations, the MSE loss, Adam~\cite{kingma2015adam}, and a batch size of 32. The first step runs two stages of 200k iterations each with a cosine learning rate schedule from $5\times10^{-3}$ to $5\times10^{-4}$, where stage~1 learns the int8 LUTs with the shifts and stage~2 freezes the shifts as integers and retrains the LUTs. The second step adds the final refinement layer and trains the whole network for 20k iterations. Both steps use exact summation, and running their LUTs with the halving adder tree of Sec.~\ref{sec:tree} without retraining gives the uncompressed model. The third step compresses this model by SKR with $\lambda$ chosen empirically among $5.6\times10^{-11}$, $3.2\times10^{-10}$, $1.8\times10^{-9}$, and $10^{-8}$ (g1--g4) and fine-tunes the knot values for 20k iterations under the deployed arithmetic. We use g3 by default and g4 for DILUT-S5 in denoising and deblocking, where g4 loses almost no accuracy. Gaussian denoising ($\sigma=15$) and JPEG deblocking (quality factor 10) follow the same steps on grayscale crops, where the upsampling layer outputs a single channel and global residual learning adds the degraded input, as in DnCNN~\cite{zhang2017dncnn}. Except in Tabs.~\ref{tab:expr}, \ref{tab:forms}, and~\ref{tab:tree}, all DILUT results come from the deployed integer model.

\subsection{Evaluation on image super-resolution}\label{sec:sr}
We evaluate $\times4$ SR on Set5~\cite{bevilacqua2012set5}, Set14~\cite{zeyde2012set14}, BSD100~\cite{martin2001bsd}, Urban100~\cite{huang2015urban100}, and Manga109~\cite{matsui2017manga109} with MATLAB bicubic downsampling and report PSNR and SSIM on the Y channel after cropping a 4-pixel border, as in ShiftLUT~\cite{zeng2026shiftlut}. Tabs.~\ref{tab:main}--\ref{tab:expr} list the published accuracy of the other methods. We call the average PSNR over these five benchmarks the five-benchmark PSNR.

Storage counts all bytes loaded on the device, including LSS offsets, knot positions, and the final refinement layer (1\,KB $=1000$\,B). The dense int8 LUTs expanded for inference take 68--427\,KB (Fig.~\ref{fig:ladder}). We recount the storage of ShiftLUT from its released LUTs, including the upsampling LUT that its paper omits for ShiftLUT-L.

Prior LUT methods report inference times on different phones such as a Galaxy S7~\cite{jo2021srlut}, a Xiaomi 11~\cite{li2022mulut,li2024tinylut,zeng2026shiftlut}, and an iQOO Neo5~\cite{liu2023rclut}. They rarely state the number of cores and often quote the times of earlier methods from the original papers. We therefore re-measure all methods except the unreleased IQ-LUT under identical settings. We run them on a Galaxy S23 Ultra (Snapdragon~8~Gen~2) for a $320\times180$ RGB input, on one performance core or on the four performance cores. We do not use all eight cores because the efficiency cores make the inference time unstable. Each time is the median of 10 runs. SR-LUT takes 8.1\,ms on one core against the 137\,ms reported in~\cite{li2022mulut,li2024tinylut}, and ShiftLUT-L takes 230.1\,ms on one core and 72.0\,ms on four cores against the reported 84\,ms~\cite{zeng2026shiftlut}.

At equal depth, DILUT shows superior performance to ShiftLUT with about half the storage at comparable inference time. DILUT-S0, S1, and S7 exceed ShiftLUT-S, \mbox{-M}, and \mbox{-L} by 0.22--0.30\,dB in five-benchmark PSNR and by 0.10--0.53\,dB on each benchmark, using 51--60\,\% of the storage at 8--12\,\% more single-core time.

With a shorter inference time than ShiftLUT-L, DILUT also shows superior performance to the best prior \mbox{1-D} LUT methods with smaller storage. DILUT-S5 runs in 0.86$\times$ the single-core time of ShiftLUT-L, uses less than half the storage of ShiftLUT-L and IQ-L8C16, and exceeds both by 0.16 and 0.12\,dB in five-benchmark PSNR. DILUT-S7 has the highest PSNR and SSIM with less storage than any \mbox{$N$-D} LUT method.

In Fig.~\ref{fig:qualsr}, DILUT-S5 avoids the ringing of SR-LUT and MuLUT and keeps thin lines and stripes sharp.

\subsection{Evaluation on image denoising and deblocking}\label{sec:dn}\label{sec:db}
The advantage carries over to denoising and deblocking (Tabs.~\ref{tab:dn} and~\ref{tab:db}), which we evaluate by PSNR on Set12~\cite{zhang2017dncnn} and BSD68~\cite{martin2001bsd} and by PSNR-B on Classic5~\cite{foi2007classic5} and LIVE1~\cite{sheikh2006live}, as in ShiftLUT. DILUT-S5 uses the same blocks as in SR, so its inference time relative to ShiftLUT-L is as in Tab.~\ref{tab:main}. With about half the storage of ShiftLUT-L, DILUT-S5 exceeds it by 0.09 and 0.14\,dB in denoising PSNR and by 0.11 and 0.02\,dB in deblocking PSNR-B, and also exceeds the DNN ARCNN~\cite{dong2015arcnn} in deblocking. DILUT-S5 removes the noise that ShiftLUT-L leaves on flat regions (Fig.~\ref{fig:qualdn}) and restores the letters more accurately across block boundaries (Fig.~\ref{fig:qualdb}).

\begin{table}[b]\centering\footnotesize
\caption{\textbf{Block forms} without output stages.\label{tab:expr}\label{tab:depth} $R^2$ and weighted $R^2$ (w$R^2$) in \%, five-benchmark PSNR, and time per depthwise/pointwise block for one pass over a $320\times180$ image (ms).}
\renewcommand{\arraystretch}{0.93}\setlength{\tabcolsep}{1.2pt}\begin{tabular}{@{}lcccccccccc@{}}\toprule
 & & \multicolumn{3}{c}{S0} & \multicolumn{3}{c}{S1} & \multicolumn{3}{c}{S7}\\\cmidrule(lr){3-5}\cmidrule(lr){6-8}\cmidrule(l){9-11}
Form & Time & $R^2$ & w$R^2$ & PSNR & $R^2$ & w$R^2$ & PSNR & $R^2$ & w$R^2$ & PSNR\\\midrule
ShiftLUT & 0.97/1.02 & -- & -- & 27.39 & -- & -- & 27.66 & -- & -- & 28.19\\\midrule
CS & 1.17/1.19 & 82.1 & 89.0 & 27.32 & 84.3 & 89.5 & 27.66 & 83.2 & 90.6 & 28.13\\
CK & 0.99/1.07 & 78.5 & 89.9 & 27.44 & 79.4 & 90.6 & 27.74 & 77.6 & 92.5 & 28.26\\
CD & 1.19/1.21 & 89.9 & 92.7 & 27.45 & 89.7 & 93.2 & 27.76 & 88.0 & 93.3 & 28.23\\\midrule
CKS & 1.68/1.90 & 86.9 & 93.9 & 27.49 & 88.8 & 94.8 & 27.83 & 90.6 & 96.5 & 28.30\\
CDS & 1.84/2.03 & 93.7 & 96.3 & 27.55 & 94.6 & 96.5 & 27.84 & 95.7 & 97.8 & 28.36\\
\textbf{CKD} & 1.66/1.82 & 92.8 & 96.9 & 27.59 & 92.8 & 97.5 & 27.88 & 93.9 & 98.4 & 28.33\\\midrule
CKDS & 2.48/2.74 & 95.4 & 98.3 & 27.58 & 96.0 & 98.6 & 27.92 & 97.2 & 99.3 & 28.35\\\midrule
\mbox{2-D} & 3.28/1.40 & -- & -- & 27.62 & -- & -- & 27.96 & -- & -- & 28.43\\
\bottomrule\end{tabular}
\end{table}
\begin{table}[t]\centering\footnotesize
\caption{\textbf{Output stages} at S7, five-benchmark PSNR. GRL is global residual learning and fin is the final refinement layer.\label{tab:forms}\label{tab:anchor}}
\renewcommand{\arraystretch}{0.93}\setlength{\tabcolsep}{5pt}\begin{tabular}{lcccc}\toprule
Form & None & +GRL & +fin & Both\\\midrule
CKS & 28.30 & 28.34 & 28.34 & 28.38\\
CDS & 28.36 & 28.42 & 28.38 & 28.44\\
\textbf{CKD (DILUT)} & 28.33 & 28.41 & 28.36 & 28.46\\
CKDS & 28.35 & 28.43 & 28.39 & 28.46\\\midrule
\mbox{2-D} & 28.43 & 28.46 & 28.45 & 28.49\\
\bottomrule\end{tabular}
\end{table}

\begin{table}[t]\centering\footnotesize
\caption{\textbf{Halving adder tree}, uncompressed LUTs, single core.\label{tab:tree}}
\renewcommand{\arraystretch}{0.93}\setlength{\tabcolsep}{4pt}\begin{tabular}{lccccc}\toprule
 & \multicolumn{2}{c}{Time (ms)} & & \multicolumn{2}{c}{Five-benchmark PSNR}\\\cmidrule(lr){2-3}\cmidrule(lr){5-6}
Model & Exact & Tree & Speed-up & Exact & Tree\\
\midrule
DILUT-S0 & 63.7 & 48.4 & 1.32$\times$ & 27.72 & 27.71 \\
DILUT-S1 & 112.5 & 78.0 & 1.44$\times$ & 27.99 & 27.98 \\
DILUT-S3 & 210.0 & 137.8 & 1.52$\times$ & 28.24 & 28.22 \\
DILUT-S5 & 308.1 & 197.9 & 1.56$\times$ & 28.38 & 28.36 \\
DILUT-S7 & 405.8 & 257.6 & 1.58$\times$ & 28.46 & 28.43 \\
\bottomrule\end{tabular}
\end{table}

\subsection{Ablation studies}\label{sec:abl}
\begingroup\widowpenalty=10000%
\paragraph{Block forms.}\label{sec:forms} In Tab.~\ref{tab:expr}, every form is trained from scratch without output stages, and its accuracy follows the weighted $R^2$ (Sec.~\ref{sec:select}). $R^2$ is averaged over depthwise and pointwise LUTs, and the time is for one block on one core with exact summation. CK is 0.05--0.08\,dB above ShiftLUT of equal depth, and the DI block adds 0.07--0.15\,dB without any output stage. CKD also exceeds CKS by 0.03--0.10\,dB with as many LUT reads. The DI block comes within 0.03--0.10\,dB of the \mbox{2-D} network at every depth with 427\,KB of dense LUTs against 12.6\,MB at S7 (Fig.~\ref{fig:ladder}), and CKDS changes the PSNR by $-0.01$ to $+0.04$\,dB for about 50\,\% more time.\par\endgroup

\paragraph{Output stages.}\label{sec:anchor} Global residual learning and the final refinement layer add 0.08 and 0.03\,dB to DILUT-S7 and 0.13\,dB together (Tab.~\ref{tab:forms}). The final refinement layer takes 512\,B and 1.8\,ms of the 197.9\,ms of DILUT-S5 on one core (0.9\,\%), and global residual learning takes 3.1\,ms (1.6\,\%). With both, DILUT exceeds CKS and CDS at equal LUT reads, matches CKDS, and is 0.03\,dB below the \mbox{2-D} network. CK with both output stages reaches 28.35\,dB, 0.11\,dB below DILUT, so the gain of the DI block is not due to the output stages.
\paragraph{Halving adder tree.}\label{sec:abltree} On the same LUTs, the halving adder tree is 1.32--1.58$\times$ faster than exact summation and lowers the five-benchmark PSNR by at most 0.03\,dB (Tab.~\ref{tab:tree}). The speed-up grows with depth, as the tree accelerates the DI blocks but not the LSB branch or the upsampling layer, which keep exact sums. Relative to ShiftLUT of equal depth, it reduces the inference time of DILUT from 1.43--1.76$\times$ to 1.08--1.12$\times$, removing 79--85\,\% of the time added by the extra LUTs.

\begin{table}[t]\centering\footnotesize
\caption{\textbf{Compression} of DILUT-S5 to about 65, 50, and 39\,KB, Set5 PSNR.\label{tab:rules}\label{tab:comp} FT is fine-tuning of the stored values (Sec.~\ref{sec:impl}).}
\renewcommand{\arraystretch}{0.93}\setlength{\tabcolsep}{3.6pt}\begin{tabular}{lcccccc}\toprule
 & \multicolumn{2}{c}{$\approx$65\,KB} & \multicolumn{2}{c}{$\approx$50\,KB} & \multicolumn{2}{c}{$\approx$39\,KB}\\\cmidrule(lr){2-3}\cmidrule(lr){4-5}\cmidrule(l){6-7}
Rule & Size & Set5 & Size & Set5 & Size & Set5\\\midrule
Dense & \multicolumn{6}{c}{325\,KB, 31.51 (31.53 with FT)}\\\midrule
EAS & 65.0\,KB & 31.37 & 49.9\,KB & 31.21 & 39.0\,KB & 30.71 \\
NUQD & 66.9\,KB & 31.49 & 51.7\,KB & 31.45 & 36.5\,KB & 31.05 \\
Uniform & 66.8\,KB & 31.43 & 51.6\,KB & 30.88 & 41.5\,KB & 30.55 \\
Greedy & 65.0\,KB & 31.45 & 49.9\,KB & 31.08 & 39.0\,KB & 30.76 \\
SKR & 65.0\,KB & \textbf{31.51} & 49.9\,KB & \textbf{31.51} & 39.0\,KB & \textbf{31.42} \\\midrule
SKR + FT & 65.0\,KB & 31.53 & 49.9\,KB & 31.52 & 39.0\,KB & 31.50 \\
\bottomrule\end{tabular}
\par\vspace{8pt}
\includegraphics[width=\columnwidth]{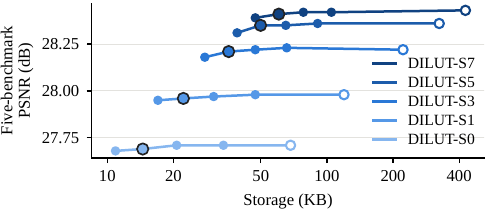}
\captionof{figure}{\textbf{SKR across depths.} Storage and five-benchmark PSNR, uncompressed (open marks) and with SKR at g1--g4 (Sec.~\ref{sec:impl}, right to left), fine-tuned. Outlined marks are g3 (Tab.~\ref{tab:main}).\label{fig:ladder}}
\end{table}

\paragraph{Compression.} SKR reduces the storage of DILUT-S5 by 6.5$\times$ with almost no loss of accuracy, and the sensitivity weight is what enables it (Tab.~\ref{tab:rules}). Without fine-tuning, SKR compresses the 325\,KB of dense LUTs to 50\,KB at g3 with a loss below 0.01\,dB in Set5 PSNR, and loses 0.09\,dB at 39\,KB (g4), where error-bounded adaptive sampling (EAS) of ShiftLUT~\cite{zeng2026shiftlut}, non-uniform quantization with distillation (NUQD) of IQ-LUT~\cite{zhang2026iqlut}, uniform spacing, and greedy removal without the sensitivity weight lose 0.46--0.96\,dB. Fine-tuning the knot values (Sec.~\ref{sec:impl}) reduces the Set5 loss at 39\,KB from 0.09 to below 0.02\,dB, whereas it raises the PSNR of the dense LUTs by only 0.02\,dB, so the recovery is not a gain from extra training. At every depth, g3 reduces the storage by 4.7--7.1$\times$ at a loss of at most 0.02\,dB in five-benchmark PSNR, and g4 by 6.3--9.1$\times$ at a loss of at most 0.05\,dB (Fig.~\ref{fig:ladder}).

\section{Conclusion}
We presented DILUT, a \mbox{1-D} LUT network that holds the interaction between inputs in each block, as \mbox{2-D} LUTs do. Its DI block sums LUTs of the reference value, the input value, and their difference, the halving adder tree compensates for most of the added inference time, and SKR reduces the storage by keeping more knots where the network output is sensitive. Across SR, denoising, and deblocking, DILUT shows superior performance to prior \mbox{1-D} LUT methods with smaller storage at comparable or shorter inference time.

{\small\bibliographystyle{ieeenat_fullname_unsrt}\bibliography{main}}

\begin{thebibliography}{52}
\providecommand{\natexlab}[1]{#1}
\providecommand{\url}[1]{\texttt{#1}}
\expandafter\ifx\csname urlstyle\endcsname\relax
  \providecommand{\doi}[1]{doi: #1}\else
  \providecommand{\doi}{doi: \begingroup \urlstyle{rm}\Url}\fi

\bibitem[Dong et~al.(2016)Dong, Loy, He, and Tang]{dong2016srcnn}
Chao Dong, Chen~Change Loy, Kaiming He, and Xiaoou Tang.
\newblock Image super-resolution using deep convolutional networks.
\newblock \emph{IEEE Transactions on Pattern Analysis and Machine
  Intelligence}, 38\penalty0 (2):\penalty0 295--307, 2016.

\bibitem[Kim et~al.(2016)Kim, Lee, and Lee]{kim2016vdsr}
Jiwon Kim, Jung~Kwon Lee, and Kyoung~Mu Lee.
\newblock Accurate image super-resolution using very deep convolutional
  networks.
\newblock In \emph{CVPR}, 2016.

\bibitem[Lim et~al.(2017)Lim, Son, Kim, Nah, and Lee]{lim2017edsr}
Bee Lim, Sanghyun Son, Heewon Kim, Seungjun Nah, and Kyoung~Mu Lee.
\newblock Enhanced deep residual networks for single image super-resolution.
\newblock In \emph{CVPR Workshops}, 2017.

\bibitem[Zhang et~al.(2018)Zhang, Li, Li, Wang, Zhong, and Fu]{zhang2018rcan}
Yulun Zhang, Kunpeng Li, Kai Li, Lichen Wang, Bineng Zhong, and Yun Fu.
\newblock Image super-resolution using very deep residual channel attention
  networks.
\newblock In \emph{ECCV}, 2018.

\bibitem[Zhang et~al.(2017)Zhang, Zuo, Chen, Meng, and Zhang]{zhang2017dncnn}
Kai Zhang, Wangmeng Zuo, Yunjin Chen, Deyu Meng, and Lei Zhang.
\newblock Beyond a {Gaussian} denoiser: Residual learning of deep {CNN} for
  image denoising.
\newblock \emph{IEEE Transactions on Image Processing}, 26\penalty0
  (7):\penalty0 3142--3155, 2017.

\bibitem[Liang et~al.(2021)Liang, Cao, Sun, Zhang, Gool, and
  Timofte]{liang2021swinir}
Jingyun Liang, Jiezhang Cao, Guolei Sun, Kai Zhang, Luc~Van Gool, and Radu
  Timofte.
\newblock {SwinIR}: Image restoration using {Swin} {Transformer}.
\newblock In \emph{ICCV Workshops}, 2021.

\bibitem[Chollet(2017)]{chollet2017xception}
Fran{\c{c}}ois Chollet.
\newblock Xception: Deep learning with depthwise separable convolutions.
\newblock In \emph{CVPR}, pages 1800--1807, 2017.

\bibitem[Howard et~al.(2017)Howard, Zhu, Chen, Kalenichenko, Wang, Weyand,
  Andreetto, and Adam]{howard2017mobilenets}
Andrew~G. Howard, Menglong Zhu, Bo Chen, Dmitry Kalenichenko, Weijun Wang,
  Tobias Weyand, Marco Andreetto, and Hartwig Adam.
\newblock {MobileNets}: Efficient convolutional neural networks for mobile
  vision applications.
\newblock \emph{arXiv preprint arXiv:1704.04861}, 2017.

\bibitem[Jacob et~al.(2018)Jacob, Kligys, Chen, Zhu, Tang, Howard, Adam, and
  Kalenichenko]{jacob2018quantization}
Benoit Jacob, Skirmantas Kligys, Bo Chen, Menglong Zhu, Matthew Tang, Andrew
  Howard, Hartwig Adam, and Dmitry Kalenichenko.
\newblock Quantization and training of neural networks for efficient
  integer-arithmetic-only inference.
\newblock In \emph{CVPR}, 2018.

\bibitem[Li et~al.(2024{\natexlab{a}})Li, Chen, Cheng, and
  Xiong]{li2024mulutpami}
Jiacheng Li, Chang Chen, Zhen Cheng, and Zhiwei Xiong.
\newblock Toward {DNN} of {LUTs}: Learning efficient image restoration with
  multiple look-up tables.
\newblock \emph{IEEE TPAMI}, 46\penalty0 (12):\penalty0 8284--8301,
  2024{\natexlab{a}}.

\bibitem[Li et~al.(2024{\natexlab{b}})Li, Guan, Lai, Ma, Gu, and
  Zhu]{li2024tinylut}
Huanan Li, Juntao Guan, Rui Lai, Sijun Ma, Lin Gu, and Zhangming Zhu.
\newblock {TinyLUT}: Tiny look-up table for efficient image restoration at the
  edge.
\newblock In \emph{NeurIPS}, 2024{\natexlab{b}}.

\bibitem[Zeng et~al.(2026)Zeng, Yu, Xiong, Hao, Sun, Zhou, and
  Wang]{zeng2026shiftlut}
Xiaolong Zeng, Yitong Yu, Shiyao Xiong, Jinhua Hao, Ming Sun, Chao Zhou, and
  Bin Wang.
\newblock {ShiftLUT}: Spatial shift enhanced look-up tables for efficient image
  restoration.
\newblock In \emph{CVPR}, 2026.

\bibitem[Yang et~al.(2025)Yang, Huang, Zhang, Yu, Yang, and
  Wong]{yang2025dnlut}
Sidi Yang, Binxiao Huang, Yulun Zhang, Dahai Yu, Yujiu Yang, and Ngai Wong.
\newblock {DnLUT}: Ultra-efficient color image denoising via channel-aware
  lookup tables.
\newblock In \emph{CVPR}, pages 7582--7591, 2025.

\bibitem[Jo and Kim(2021)]{jo2021srlut}
Younghyun Jo and Seon~Joo Kim.
\newblock Practical single-image super-resolution using look-up table.
\newblock In \emph{CVPR}, 2021.

\bibitem[Li et~al.(2022)Li, Chen, Cheng, and Xiong]{li2022mulut}
Jiacheng Li, Chang Chen, Zhen Cheng, and Zhiwei Xiong.
\newblock {MuLUT}: Cooperating multiple look-up tables for efficient image
  super-resolution.
\newblock In \emph{ECCV}, 2022.

\bibitem[Ma et~al.(2022)Ma, Zhang, Zhou, and Lu]{ma2022splut}
Cheng Ma, Jingyi Zhang, Jie Zhou, and Jiwen Lu.
\newblock Learning series-parallel lookup tables for efficient image
  super-resolution.
\newblock In \emph{ECCV}, 2022.

\bibitem[Huang et~al.(2024)Huang, Li, Ran, Li, Zhou, Yu, and
  Wong]{huang2024hklut}
Binxiao Huang, Jason Chun~Lok Li, Jie Ran, Boyu Li, Jiajun Zhou, Dahai Yu, and
  Ngai Wong.
\newblock Hundred-kilobyte lookup tables for efficient single-image
  super-resolution.
\newblock In \emph{IJCAI}, 2024.

\bibitem[Yin and Shen(2024)]{yin2024ecnn}
Kai Yin and Jie Shen.
\newblock Expanded convolutional neural network based look-up tables for high
  efficient single-image super-resolution.
\newblock In \emph{ACM MM}, pages 1692--1700, 2024.

\bibitem[Liu et~al.(2025)Liu, Wang, Vaidya, Ruehle, Halverson,
  Solja{\v{c}}i{\'c}, Hou, and Tegmark]{liu2025kan}
Ziming Liu, Yixuan Wang, Sachin Vaidya, Fabian Ruehle, James Halverson, Marin
  Solja{\v{c}}i{\'c}, Thomas~Y. Hou, and Max Tegmark.
\newblock {KAN}: {K}olmogorov--{A}rnold networks.
\newblock In \emph{ICLR}, 2025.

\bibitem[Adams and Sharlet(2022)]{adams2022averaging}
Andrew Adams and Dillon Sharlet.
\newblock Better fixed-point filtering with averaging trees.
\newblock \emph{Proc. ACM Comput. Graph. Interact. Tech.}, 5\penalty0
  (3):\penalty0 32:1--32:8, 2022.

\bibitem[Zhang et~al.(2025)Zhang, Wang, Ma, Zhou, and Lu]{zhang2025lisplut}
Jingyi Zhang, Ziwei Wang, Cheng Ma, Jie Zhou, and Jiwen Lu.
\newblock Learning extensible series-parallel lookup tables for efficient image
  super-resolution.
\newblock \emph{IJCV}, 133:\penalty0 6873--6895, 2025.

\bibitem[Liu et~al.(2023)Liu, Ding, Li, Sun, Wen, and Wang]{liu2023rclut}
Guandu Liu, Yukang Ding, Mading Li, Ming Sun, Xing Wen, and Bin Wang.
\newblock Reconstructed convolution module based look-up tables for efficient
  image super-resolution.
\newblock In \emph{ICCV}, 2023.

\bibitem[Li et~al.(2024)Li, Li, and Xiong]{li2024dfc}
Yinglong Li, Jiacheng Li, and Zhiwei Xiong.
\newblock Look-up table compression for efficient image restoration.
\newblock In \emph{CVPR}, 2024.

\bibitem[Xu et~al.(2025)Xu, Yang, Liu, Liu, Tang, and Wu]{xu2025autolut}
Yuheng Xu, Shijie Yang, Xin Liu, Jie Liu, Jie Tang, and Gangshan Wu.
\newblock {AutoLUT}: {LUT}-based image super-resolution with automatic sampling
  and adaptive residual learning.
\newblock In \emph{CVPR}, 2025.

\bibitem[Zhang and Wu(2025)]{zhang2025rfelut}
Xi Zhang and Xiaolin Wu.
\newblock Receptive field expanded look-up tables for vision inference:
  Advancing from low-level to high-level tasks.
\newblock \emph{arXiv preprint arXiv:2510.10522}, 2025.

\bibitem[Zhang et~al.(2026)Zhang, Dong, Chai, Zhou, Xu, Cheng, and
  Song]{zhang2026iqlut}
Yuxuan Zhang, Zhikai Dong, Xinning Chai, Xiangyun Zhou, Yi Xu, Zhengxue Cheng,
  and Li Song.
\newblock {IQ-LUT}: Interpolated and quantized {LUT} for efficient image
  super-resolution.
\newblock In \emph{ICASSP}, 2026.

\bibitem[Yin and Shen(2024)]{yin2024eclut}
Kai Yin and Jie Shen.
\newblock Efficient look-up table from expanded convolutional network for
  accelerating image super-resolution.
\newblock In \emph{AAAI}, pages 6720--6728, 2024.

\bibitem[Hastie and Tibshirani(1986)]{hastie1986gam}
Trevor Hastie and Robert Tibshirani.
\newblock Generalized additive models.
\newblock \emph{Statistical Science}, 1\penalty0 (3):\penalty0 297--310, 1986.

\bibitem[Friedman and Stuetzle(1981)]{friedman1981ppr}
Jerome~H. Friedman and Werner Stuetzle.
\newblock Projection pursuit regression.
\newblock \emph{Journal of the American Statistical Association}, 76\penalty0
  (376):\penalty0 817--823, 1981.

\bibitem[Hoang et~al.(2026)Hoang, Gupta, and Harris]{hoang2025kanele}
Duc Hoang, Aarush Gupta, and Philip Harris.
\newblock {KANEL\'E}: {K}olmogorov--{A}rnold networks for efficient {LUT}-based
  evaluation.
\newblock In \emph{ACM/SIGDA International Symposium on Field Programmable Gate
  Arrays (FPGA)}, pages 44--55, 2026.

\bibitem[Wennersten et~al.(2017)Wennersten, Str{\"o}m, Wang, Andersson,
  Sj{\"o}berg, and Enhorn]{wennersten2017bilateral}
Per Wennersten, Jacob Str{\"o}m, Ying Wang, Kenneth Andersson, Rickard
  Sj{\"o}berg, and Jack Enhorn.
\newblock Bilateral filtering for video coding.
\newblock In \emph{IEEE Visual Communications and Image Processing (VCIP)},
  pages 1--4, 2017.

\bibitem[Yu et~al.(2020)Yu, Zhao, Wang, Qin, Su, Li, Zhou, and
  Zhao]{yu2020cdcn}
Zitong Yu, Chenxu Zhao, Zezheng Wang, Yunxiao Qin, Zhuo Su, Xiaobai Li, Feng
  Zhou, and Guoying Zhao.
\newblock Searching central difference convolutional networks for face
  anti-spoofing.
\newblock In \emph{CVPR}, pages 5294--5304, 2020.

\bibitem[Su et~al.(2021)Su, Liu, Yu, Hu, Liao, Tian, Pietik{\"a}inen, and
  Liu]{su2021pidinet}
Zhuo Su, Wenzhe Liu, Zitong Yu, Dewen Hu, Qing Liao, Qi Tian, Matti
  Pietik{\"a}inen, and Li Liu.
\newblock Pixel difference networks for efficient edge detection.
\newblock In \emph{ICCV}, pages 5097--5107, 2021.

\bibitem[LeCun et~al.(1989)LeCun, Denker, and Solla]{lecun1989obd}
Yann LeCun, John Denker, and Sara Solla.
\newblock Optimal brain damage.
\newblock In \emph{NeurIPS}, 1989.

\bibitem[Nagel et~al.(2020)Nagel, Amjad, van Baalen, Louizos, and
  Blankevoort]{nagel2020adaround}
Markus Nagel, Rana~Ali Amjad, Mart van Baalen, Christos Louizos, and Tijmen
  Blankevoort.
\newblock Up or down? {A}daptive rounding for post-training quantization.
\newblock In \emph{ICML}, 2020.

\bibitem[Frantar et~al.(2022)Frantar, Singh, and Alistarh]{frantar2022obc}
Elias Frantar, Sidak~Pal Singh, and Dan Alistarh.
\newblock Optimal brain compression: A framework for accurate post-training
  quantization and pruning.
\newblock In \emph{NeurIPS}, 2022.

\bibitem[Frantar et~al.(2023)Frantar, Ashkboos, Hoefler, and
  Alistarh]{frantar2023gptq}
Elias Frantar, Saleh Ashkboos, Torsten Hoefler, and Dan Alistarh.
\newblock {GPTQ}: Accurate post-training quantization for generative
  pre-trained transformers.
\newblock In \emph{ICLR}, 2023.

\bibitem[Visvalingam and Whyatt(1993)]{visvalingam1993line}
M. Visvalingam and J.~D. Whyatt.
\newblock Line generalisation by repeated elimination of points.
\newblock \emph{The Cartographic Journal}, 30\penalty0 (1):\penalty0 46--51,
  1993.

\bibitem[Keys(1981)]{keys1981cubic}
R. Keys.
\newblock Cubic convolution interpolation for digital image processing.
\newblock \emph{IEEE Transactions on Acoustics, Speech, and Signal Processing},
  29\penalty0 (6):\penalty0 1153--1160, 1981.

\bibitem[Chapelle and Erhan(2011)]{chapelle2011hfprecond}
Olivier Chapelle and Dumitru Erhan.
\newblock Improved preconditioner for {Hessian} free optimization.
\newblock In \emph{NIPS Workshop on Deep Learning and Unsupervised Feature
  Learning}, 2011.

\bibitem[Martens et~al.(2012)Martens, Sutskever, and
  Swersky]{martens2012curvature}
James Martens, Ilya Sutskever, and Kevin Swersky.
\newblock Estimating the {Hessian} by back-propagating curvature.
\newblock In \emph{ICML}, 2012.

\bibitem[Bengio et~al.(2013)Bengio, L{\'e}onard, and Courville]{bengio2013ste}
Yoshua Bengio, Nicholas L{\'e}onard, and Aaron Courville.
\newblock Estimating or propagating gradients through stochastic neurons for
  conditional computation.
\newblock \emph{arXiv preprint arXiv:1308.3432}, 2013.

\bibitem[Agustsson and Timofte(2017)]{agustsson2017div2k}
Eirikur Agustsson and Radu Timofte.
\newblock {NTIRE} 2017 challenge on single image super-resolution: Dataset and
  study.
\newblock In \emph{CVPR Workshops}, 2017.

\bibitem[Kingma and Ba(2015)]{kingma2015adam}
Diederik~P. Kingma and Jimmy Ba.
\newblock Adam: A method for stochastic optimization.
\newblock In \emph{ICLR}, 2015.

\bibitem[Dong et~al.(2015)Dong, Deng, Loy, and Tang]{dong2015arcnn}
Chao Dong, Yubin Deng, Chen~Change Loy, and Xiaoou Tang.
\newblock Compression artifacts reduction by a deep convolutional network.
\newblock In \emph{ICCV}, 2015.

\bibitem[Bevilacqua et~al.(2012)Bevilacqua, Roumy, Guillemot, and
  Alberi-Morel]{bevilacqua2012set5}
Marco Bevilacqua, Aline Roumy, Christine Guillemot, and Marie-Line
  Alberi-Morel.
\newblock Low-complexity single-image super-resolution based on nonnegative
  neighbor embedding.
\newblock In \emph{BMVC}, 2012.

\bibitem[Zeyde et~al.(2012)Zeyde, Elad, and Protter]{zeyde2012set14}
Roman Zeyde, Michael Elad, and Matan Protter.
\newblock On single image scale-up using sparse-representations.
\newblock In \emph{Curves and Surfaces}, pages 711--730, 2012.

\bibitem[Martin et~al.(2001)Martin, Fowlkes, Tal, and Malik]{martin2001bsd}
David Martin, Charless Fowlkes, Doron Tal, and Jitendra Malik.
\newblock A database of human segmented natural images and its application to
  evaluating segmentation algorithms and measuring ecological statistics.
\newblock In \emph{ICCV}, 2001.

\bibitem[Huang et~al.(2015)Huang, Singh, and Ahuja]{huang2015urban100}
Jia-Bin Huang, Abhishek Singh, and Narendra Ahuja.
\newblock Single image super-resolution from transformed self-exemplars.
\newblock In \emph{CVPR}, 2015.

\bibitem[Matsui et~al.(2017)Matsui, Ito, Aramaki, Fujimoto, Ogawa, Yamasaki,
  and Aizawa]{matsui2017manga109}
Yusuke Matsui, Kota Ito, Yuji Aramaki, Azuma Fujimoto, Toru Ogawa, Toshihiko
  Yamasaki, and Kiyoharu Aizawa.
\newblock Sketch-based manga retrieval using {Manga109} dataset.
\newblock \emph{Multimedia Tools and Applications}, 76\penalty0 (20):\penalty0
  21811--21838, 2017.

\bibitem[Foi et~al.(2007)Foi, Katkovnik, and Egiazarian]{foi2007classic5}
Alessandro Foi, Vladimir Katkovnik, and Karen Egiazarian.
\newblock Pointwise shape-adaptive {DCT} for high-quality denoising and
  deblocking of grayscale and color images.
\newblock \emph{IEEE Transactions on Image Processing}, 16\penalty0
  (5):\penalty0 1395--1411, 2007.

\bibitem[Sheikh et~al.(2006)Sheikh, Sabir, and Bovik]{sheikh2006live}
Hamid~R. Sheikh, Muhammad~F. Sabir, and Alan~C. Bovik.
\newblock A statistical evaluation of recent full reference image quality
  assessment algorithms.
\newblock \emph{IEEE Transactions on Image Processing}, 15\penalty0
  (11):\penalty0 3440--3451, 2006.

\end{thebibliography}
\end{document}